\documentclass{article} %
\usepackage{iclr2027_conference,times}

\usepackage{amsmath,amsfonts,bm}

\def\eqref#1{equation~\ref{#1}}

\def\1{\bm{1}}

\DeclareMathAlphabet{\mathsfit}{\encodingdefault}{\sfdefault}{m}{sl}
\SetMathAlphabet{\mathsfit}{bold}{\encodingdefault}{\sfdefault}{bx}{n}

\DeclareMathOperator*{\argmax}{arg\,max}

\usepackage{hyperref}
\usepackage{url}

\usepackage{graphicx}
\usepackage{wrapfig}
\graphicspath{{figures/}}
\usepackage{booktabs}
\usepackage{amsmath,amssymb}
\usepackage{amsthm}
\theoremstyle{definition}
\newtheoremstyle{iclrprop}{6pt}{6pt}{}{}{\bfseries}{.}{.5em}{}
\theoremstyle{iclrprop}
\newtheorem{proposition}{Proposition}
\usepackage{microtype}
\usepackage[font=small,labelfont=bf,skip=4pt]{caption}
\usepackage{tcolorbox}
\usepackage{colortbl}   %
\usepackage{mathtools}
\usepackage{multirow}

\definecolor{revcolor}{RGB}{0,0,0}
\newcommand{\rev}[1]{\textcolor{revcolor}{#1}}
\newenvironment{revblock}{\color{revcolor}}{}

  \usepackage{tcolorbox}            %
  \tcbuselibrary{skins,breakable}
  \usepackage{fontawesome5}
  \usepackage{enumitem}
  \usepackage{wrapfig}
  \usepackage{pgfplots}
  \pgfplotsset{compat=1.18}
  \usepgfplotslibrary{groupplots}
  \usetikzlibrary{arrows.meta,positioning,calc,shapes.misc}

  \definecolor{insightbg}{RGB}{232,243,246}
  \definecolor{insightbar}{RGB}{125,170,185}
  \definecolor{cntc}{RGB}{178,34,34}    %
  \definecolor{remc}{RGB}{31,90,150}    %
  \newtcolorbox{insight}{%
    enhanced, breakable, sharp corners, frame hidden,
    colback=insightbg,
    borderline west={3pt}{0pt}{insightbar},
    boxsep=0pt, left=8pt, right=8pt, top=5pt, bottom=5pt,
    before skip=6pt, after skip=6pt,
    before upper={\faLightbulb[regular]~}}

\newcommand{\abit}{\alpha}
\newcommand{\rate}{\lambda}
\newcommand{\lamst}{\lambda^{\star}}
\newcommand{\pisig}{\pi_{\sigma}}
\newcommand{\pisiga}{\pi_{\sigma\alpha}}

\newcommand{\callA}{\mathsf{A}}          %
\newcommand{\callB}{\mathsf{B}}
\newcommand{\kacc}{k_{\mathrm{acc}}}     %
\newcommand{\kcheap}{k_{\mathrm{cheap}}} %

\title{Same Agent, Different Conclusion:\\ Why Recovery-Method Comparisons Are\\ Underspecified}

\author{
  Ruofan Xing$^{1}$\quad
  Yangbo Wei$^{2}$\quad
  Xuan Zhang$^{1}$\quad
  Lei He$^{2}$ \\
  $^{1}$Northeastern University, USA\qquad
  $^{2}$Shanghai Jiao Tong University, China \\
  \texttt{\{xing.ruo,xuan.zhang\}@northeastern.edu} \\
  \texttt{yangforever@sjtu.edu.cn}
}

\iclrfinalcopy

\begin{document}

\maketitle
\lhead{Under review}

\begin{abstract}
Tool-using agents recover from execution failures by retrying a call or switching tools, which is
what lets one finish in a complex environment. Every comparison of such methods is
scored by a rule that either counts the calls or ignores them, and \rev{each case can decide the
result}. Where they are counted, a repair that should have rescued a failure turns a correct episode
into a wrong one: a tool returns empty, the agent retries, and the extra call breaks the match
against the gold answer. The effect is not incidental: a reference agent, the middleware it
ships with, and a benchmark's checker compose into it, emptying half the tool returns takes
it from $0.900$ to $0.2625$ while emitting $93\%$ more calls; \rev{a fixed repair policy falls the
same way, and its} identical runs scored with
recovery calls excluded show no drop. Where they are not counted, the recommended method depends instead on
how accuracy is traded against tokens: across $50{,}050$ episodes over nine recovery methods and five
benchmarks, four standard ways of making that trade recommend different methods. Both are decidable
before an experiment runs: which case applies is stated in the scoring rule, and the weight at which
a ranking changes is a function of accuracy and \rev{tokens}. A recovery comparison has to state
what counts as success, and what success is worth against cost.
\end{abstract}
\vspace{-8pt}

\section{Introduction}
\label{sec:intro}

A tool-using agent acts in an environment it does not control. A return can be empty, an API
can time out, an argument can be rejected, and an interface can change after the prompt was written.
A reliable agent would not only execute a plan but also recover by
retrying a call, switching tools, or replanning what follows. Recovery has become a
standard component rather than an accessory as tool-use systems move from controlled benchmarks
towards deployment, and a growing set of benchmarks measures it
\citep{yao2024tau, barres2025tau2,zhu2026toolmaze, soni2026toolfailbench}. A natural question follows:
does recovery help, and which method recovers best?

That question is not as simple as it looks. Suppose a task requires two tool calls and one tool
returns nothing. A sensible agent retries that call and completes the task. If the benchmark
scores by comparing emitted calls against gold calls, the retry adds a third call, and the
episode is marked wrong although the work was repaired. \rev{The task was completed; the
call-matching rule, applied to compare recovery methods, scores it as a failure.}

\rev{This inversion, a completed task scored as a failure,} points to an explanation simpler than any property of the methods: a conclusion about
recovery can be produced by the evaluation. Where a scorer checks final outcome, an extra call
costs only compute, so retrying a failed generation is Pareto-efficient on unit-test-scored
HumanEval \citep{kapoor2025agents, chen2021codex}. Because
calls cannot be retracted, where a scorer compares emitted calls against
gold calls \citep{patil2025bfcl}, same extra call changes correctness outright.
Which of the two a benchmark is is already written in the scoring rule.

BFCL's AST checker 
matches emitted calls against gold calls as multisets, so one extra call breaks the match
and costs the whole episode. GeoAgentBench's
tool-selection score compares the same multisets but grades the mismatch, so extra calls
cost in proportion to their number \citep{geoagentbench}. Their other rules read
the answer, not the trace: BFCL's multi-turn checker scores the object state after
execution, GeoAgentBench's parameter accuracy compares gold steps against the last attempt so earlier retries go unseen, $\tau^2$-bench asks whether the gold actions were taken,
which extra actions cannot undo \citep{barres2025tau2}, and ToolFailBench assigns each task an
outcome class \citep{soni2026toolfailbench}. \rev{Each of these rules fits the purpose its benchmark
was built for, and recovery is not that purpose; what this paper examines is their reuse to compare
recovery methods.}

\begin{figure}[t]
\centering
\includegraphics[width=\linewidth]{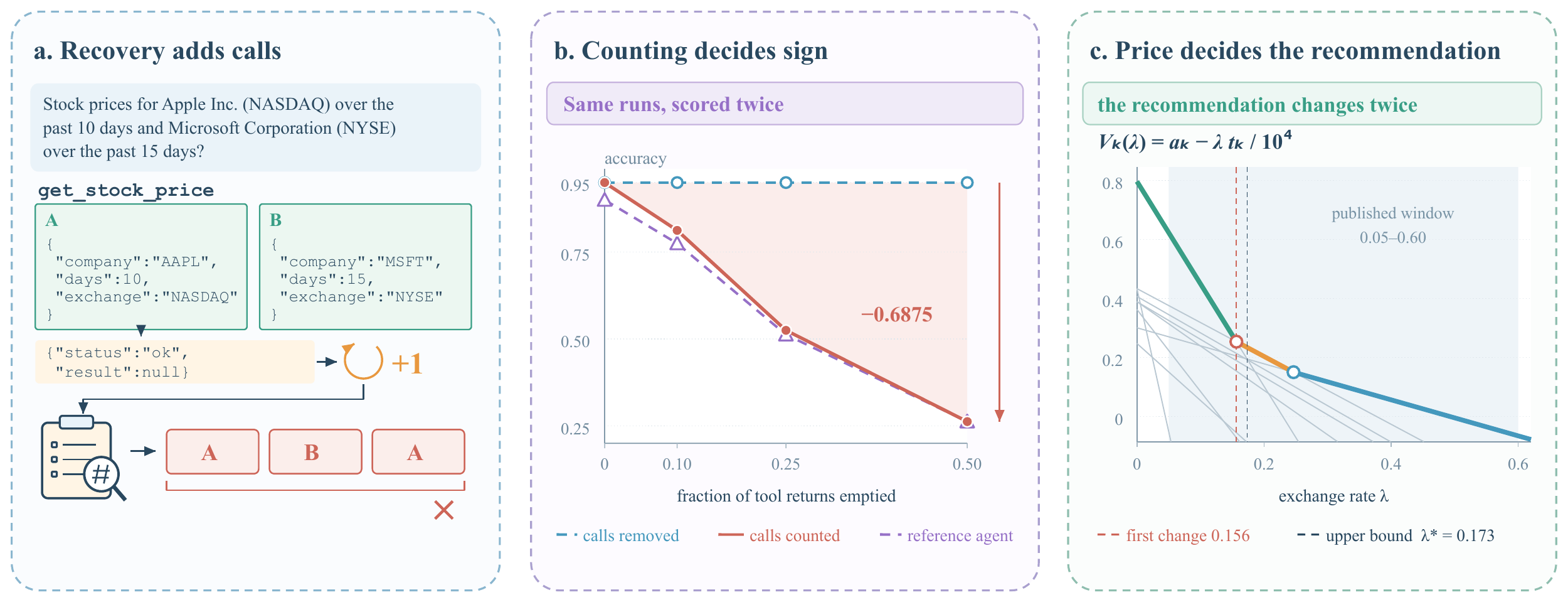}
\caption{\textbf{The same recovery looks harmful or beneficial depending on scoring rule.}
\textbf{(a)} One call return is empty, and retry makes one more. The checker rejects the episode on the count. \textbf{(b)} The same episodes
scored twice across four injection rates; the recovering policy is specified in
Section~\ref{sec:bit}. \textbf{(c)} Nine methods on ParallelQA, the highest
line at each price being the recommended method. Section~\ref{sec:rate} gives the counts over all methods.}
\label{fig:layers}
\vspace{-15pt}
\end{figure}

A controlled intervention separates the two readings. LangChain's reference agent \citep{langchain},
its bundled error-handling middleware, and the official BFCL checker each have a defensible
design goal alone; composed, they produce the inversion: emptying half the tool returns takes
accuracy from $0.900$ to $0.2625$ while the agent emits $93\%$ more calls. To tell a harder task from
a stricter rule, the identical \rev{runs of a fixed repair policy} are scored twice, once with the recovery calls admitted
to the comparison and once without them
(Figure~\ref{fig:layers}). The first scoring collapses and the second does not. Tasks, faults,
detector decisions and recovery actions are unchanged across the pair, so the same recovery yields
opposite conclusions under two evaluations.

Removing that penalty does not say which method recovers best. Once several methods improve
outcomes, they separate along another axis, some buying accuracy with more reasoning and
retries while others accept slightly lower success at lower cost. The question is incomplete, because comparison needs something it rarely states: what extra accuracy is worth
in extra compute?

That is the second place where an evaluation decides the conclusion. For a finished set of
experiments, accuracy and token cost can stay exactly as measured while the ranking changes,
since it depends on the rate at which one trades for the other. The rate is not only observable by sweeping it:
for a given accuracy-cost objective, the point where one method overtakes another follows from the
two columns a comparison already prints. Across $50{,}050$ episodes over nine recovery methods
\rev{\citep{yao2022react, wang2023selfconsistency, shinn2023reflexion, sun2023adaplanner}} and five
benchmarks \rev{\citep{kim2024llmcompiler, chen2021finqa, patil2025bfcl, zhu2026toolmaze}},
four standard ways of making that trade recommend two or three different methods.

The two phenomena arise at different stages of an evaluation: the first decides whether a recovery
is scored as a success, and the second decides which recovery method is worth choosing. The first
can reverse the \emph{sign} of recovery's effect; the second can reverse the \emph{order} of the
methods. Our contributions are as follows:
\vspace{-5pt}
\begin{itemize}
  \item A characterization of when a scoring rule structurally penalizes recovery, obtained by
        reading the official checkers of current tool-use benchmarks rather than by running them.\vspace{-1pt}
  \item A controlled scoring intervention that isolates this penalty: identical runs are scored
        with recovery calls counted and removed, with tasks, faults and agent behavior held fixed.\vspace{-1pt}
  \item Across nine methods, five benchmarks and $50{,}050$ episodes, evidence that where recovery
        is not penalized, the recommended method hinges on the accuracy--cost trade-off; the price
        at which it changes follows from the accuracy and cost columns already reported.\vspace{-1pt}
\end{itemize}

Whether recovery helps, and which method recovers best, cannot be answered apart from the
evaluation. A recovery comparison should therefore state at least two things:
\textbf{what counts as success}, and \textbf{what success is worth against cost}.
\vspace{-10pt}

\section{Problem Formulation}
\label{sec:form}

Comparing two recovery methods looks simple: run both and see which scores higher.
Yet the conclusion of such a comparison implicitly answers two questions:
\emph{what the scorer reads} (Section~\ref{sec:form-bit}) and
\emph{what accuracy is worth in cost} (Section~\ref{sec:form-rate}).
Answer either one differently, and the same execution records can support opposite conclusions.
Section~\ref{sec:form-joint} shows when the conclusion changes.

\subsection{Why is a successful repair scored as a failure?}
\label{sec:form-bit}

\noindent\textbf{An example.}
A task requires two tool calls, $\callA$ and $\callB$. During execution, $\callA$ returns an empty
result, and the agent retries $\callA$ and completes the task correctly. The scorer, however,
matches the emitted calls against the gold answer: the agent issued $\callA, \callB, \callA$,
whereas the gold answer contains only $\callA, \callB$, so the extra $\callA$ makes the episode wrong.
The task was solved, yet the score is zero (Figure~\ref{fig:layers}(a)).

\noindent\textbf{What the scorer sees.}
An episode leaves two things behind: the tool calls the agent emitted, and its final answer.
Since it is the repeated $\callA$ that the scorer penalizes, multiplicities must be kept.
We therefore record the emitted calls as a multiset $C$, and the calls in the gold answer as a
multiset $G$.

\noindent\textbf{Which of the two does a rule read?}
Benchmarks differ: some match $C$ against $G$, others check only the final answer.
We separate the two classes with a binary indicator $\abit \in \{0,1\}$, setting $\abit = 1$ when
the score can be affected by calls in $C$ that do not appear in $G$, and $\abit = 0$ when it depends
on the final answer \rev{or state} alone. Since $\abit$ is a property of scoring rule rather than of how agent runs, it can be determined by reading the scorer's code, which Table~\ref{tab:census} does for
six rules shipped with current suites.

\noindent\textbf{Measuring the extra calls.}
Treating a multiset as a map from calls to multiplicities, let
$(C \cap G)(x) = \min\{C(x), G(x)\}$ and $(C - G)(x) = \max\{C(x) - G(x), 0\}$.
We count matched and extra calls by
\begin{equation*}
  m(C,G) \coloneqq \lvert C \cap G \rvert, \qquad u(C,G) \coloneqq \lvert C - G \rvert ,
\end{equation*}
so that $m = 2$ and $u = 1$ in the example. Holding the final answer \rev{or state} fixed and suppressing it
from notation, we call a scoring rule $s$ \emph{call-sensitive} if
$s(C,G) = h\big(m(C,G), u(C,G)\big)$ for some $h$ that is non-decreasing in $m$ and
non-increasing in $u$. Exact matching is call-sensitive, since
$\mathbf{1}[C = G] = \mathbf{1}[m = \lvert G \rvert]\,\mathbf{1}[u = 0]$, and so are graded
terms such as precision $m/(m+u)$.

\begin{table}[b]
\caption{\textbf{Six scoring rules with current tool-use suites}. $\abit=1$ where the score depends on emitted calls the gold answer does not contain, and
$u(C,G)$ counts those calls (Section~\ref{sec:form-bit}). \rev{Appendix~\ref{app:reproducibility} gives the file and function each row is read from.}}
\label{tab:census}
\begin{center}
\small
\setlength{\tabcolsep}{5pt}
\begin{tabular}{@{}llcp{2.7cm}@{}}
\toprule
\textbf{Scoring rule} & \textbf{What the score reads} & $\boldsymbol{\abit}$ & \textbf{Cost of an extra call} \\
\midrule
BFCL, AST checker \citep{patil2025bfcl}                & call multiset, exact match     & $1$ & the whole episode \\
GeoAgentBench, tool selection \citep{geoagentbench}    & call multiset, graded          & $1$ & grows with $u(C,G)$ \\
\midrule
BFCL, multi-turn checker          & state after execution          & $0$ & \multirow{4}{=}{\rev{none beyond its effect on the final state}} \\
GeoAgentBench, parameter accuracy & gold steps vs.\ last attempt   & $0$ & \\
$\tau^2$-bench, action check \citep{barres2025tau2}     & whether gold actions are taken & $0$ & \\
ToolFailBench  \citep{soni2026toolfailbench}                   & outcome class per task         & $0$ & \\
\bottomrule
\end{tabular}
\end{center}
\end{table}

\noindent\textbf{Recovery in symbols.}
Let $C_0$ denote the calls the agent would emit without recovering. Recovery (a retry, a tool
switch, a replan) appends a collection of calls $\Delta$, so that
\begin{equation*}
  C = C_0 \uplus \Delta, \qquad \Delta \neq \emptyset ,
\end{equation*}
where $\uplus$ denotes multiset sum, under which multiplicities add.

\begin{proposition}[Call-sensitive rules]
\label{prop:line1}
Let $s$ be a call-sensitive scoring rule and $C = C_0 \uplus \Delta$ with $\Delta \neq \emptyset$.
Suppose recovery adds no gold call that $C_0$ lacks, i.e.\ $C \cap G = C_0 \cap G$. Then
$u(C,G) = u(C_0,G) + \lvert \Delta \rvert$ and $s(C,G) \le s(C_0,G)$.
If moreover $C_0 = G$, the condition holds automatically, and under exact matching
$s(C,G) = \mathbf{1}[C = G]$ episode turns from correct to wrong.
\end{proposition}

\noindent
Let $a_k(\abit)$ denote the accuracy of method $k$ under a rule of class $\abit$.
Whenever the rule strictly penalizes extra calls and method $k$'s recovery appends calls on
episodes that would otherwise be scored correct,
\begin{equation}
  a_k(1) \;<\; a_k(0).
  \label{eq:line1}
\end{equation}

\subsection{When recovery is not penalized, which method is better?}
\label{sec:form-rate}

Under a rule with $\abit = 0$, recovery is not penalized directly, yet the comparison does not
become simpler: one method may buy higher accuracy with more reasoning and retries, while another
is slightly less accurate but far cheaper. Accuracy alone cannot decide between them, and prior
work accordingly prices cost into the comparison \citep{wang2024token,errres2026}.

\noindent\textbf{Pricing cost.}
Let $t_k$ denote the average number of tokens method $k$ consumes per episode, and let
$\rate \ge 0$ be an exchange rate: the amount of accuracy that $10^4$ tokens are worth.
The additive form score of method $k$ is its accuracy minus its priced cost,
\begin{equation}
  V_k(\rate) \;\coloneqq\; a_k \;-\; \rate \, \frac{t_k}{10^4},
  \label{eq:line2}
\end{equation}
where $a_k$ abbreviates $a_k(\abit)$ once $\abit$ is fixed. Larger $\rate$ means more weight on cost.

\noindent\textbf{A geometric view.}
Once the results table is fixed, $V_k$ is a line in $\rate$ with intercept $a_k$ and slope
$-t_k/10^4$: the more tokens a method consumes, the faster its line falls. At a given $\rate$,
the highest line is the method most worth choosing at that price, and where two lines cross,
the comparison recommends different methods on either side (Figure~\ref{fig:layers}(c)).

\subsection{When does the conclusion change?}
\label{sec:form-joint}

\noindent\textbf{Both questions determine the conclusion.}
The method a comparison recommends is
\begin{equation}
  k^{\star}(\abit, \rate) \;=\; \argmax_{k} \Big[\, a_k(\abit) \;-\; \rate \, \frac{t_k}{10^4} \,\Big].
  \label{eq:winner}
\end{equation}
$\abit$ selects which accuracy column is used, and $\rate$ sets how that column is traded against
cost. Because $\abit$ changes $a_k$ and no value of $\rate$ can undo that change, the two
must be declared separately. Since $\abit$ is fixed by the scoring rule, remaining question is
at what price the recommendation changes.

\noindent\textbf{Locating the change.}
At $\rate = 0$ the most accurate method is recommended; as $\rate \to \infty$, the cheapest.
Unless the two coincide, the recommendation must change in between.
Several methods may tie for the highest accuracy; let $\kacc$ be the cheapest among them, and let
$\kcheap$ be the cheapest method overall. Setting $V_{\kacc}(\rate) = V_{\kcheap}(\rate)$ and solving
for $\rate$ gives
\begin{equation}
  \lamst \;\coloneqq\; \frac{\big(a_{\kacc} - a_{\kcheap}\big) \cdot 10^4}{t_{\kacc} - t_{\kcheap}} .
  \label{eq:lamstar}
\end{equation}
The numerator is the extra accuracy $\kacc$ delivers and the denominator the extra cost it incurs,
so $\lamst$ is exactly the price at which the former pays for the latter.

\begin{proposition}[Reordering bound]
\label{prop:lamstar}
Let $\kacc$ be the cheapest of the most accurate methods and $\kcheap$ the cheapest method overall.
If $\kacc = \kcheap$, then $\kacc$ maximizes $V_k(\rate)$ for every $\rate \ge 0$, and the
recommendation does not depend on the price.
Otherwise $t_{\kcheap} < t_{\kacc}$, and $\kacc$ is not the sole maximizer of $V_k(\rate)$
for any $\rate \ge \lamst$.
\end{proposition}

\noindent
The bound is one-sided: a third method, intermediate in both accuracy and cost, may overtake
$\kacc$ before $\lamst$, so $\lamst$ guarantees that recommendation has changed \emph{by} that
price, not that it holds \emph{until} then. Proofs of both propositions are in
Appendix~\ref{app:proofs}. $\abit$ and $\lamst$ are available before run:
the former is written in scoring rule, and the latter follows from the accuracy and cost a paper already reports.

\section{Does the Scorer Penalize Recovery?}
\label{sec:bit}

\begin{figure}[t]
\centering
\includegraphics[width=\linewidth]{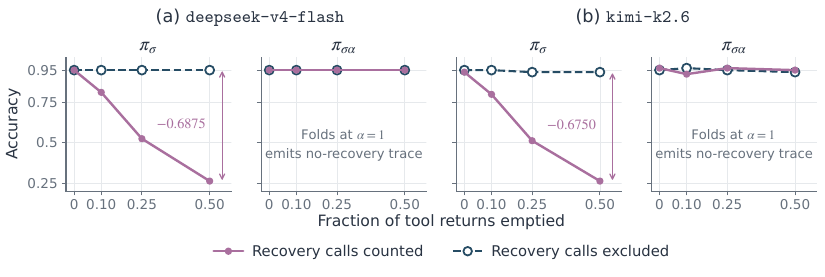}
\caption{Effect of the scoring rule on recovery. Each panel sweeps the fraction $r$ of emptied
tool returns and scores one set of traces twice: \emph{counted} keeps the recovery calls,
\emph{removed} drops them before comparison with the gold answer. $\pisig$ follows a fixed repair
ladder; $\pisiga$ reads $\abit$ first and does not repair when $\abit = 1$.}
\label{fig:bit}
\vspace{-6pt}
\end{figure}

Proposition~\ref{prop:line1} says that under call-sensitive rules, recovery can only keep
score unchanged or lower it. This is arithmetic, and it leaves three questions open: does the
penalty arise with \emph{published} components, does a measured loss \emph{belong} to rule
rather than to faults that made task harder, and what is \emph{reading} $\abit$ worth?

\subsection{How can the penalty be made visible?}
\label{sec:bit-setup}

\noindent\textbf{Tasks and models.}
We score with BFCL's AST checker on its parallel category, a typical $\abit = 1$ rule
\citep{patil2025bfcl}. Of its 200 tasks, the first 120 were used to develop detector and
the repair ladder; we report only on the remaining 80, since how often recovery triggers, and
the size of the penalty, depends on development choices. The models are \texttt{deepseek-v4-flash}
and \texttt{kimi-k2.6}.

\noindent\textbf{Injecting faults.}
We empty a tool's return: the call reports success but carries nothing. Whether a call is emptied
is a deterministic function of the task, the tool, the arguments and the occurrence index, so all
configurations meet same fault on same call,
while a retry counts as a new occurrence and may come back filled. The fraction $r$ of emptied
returns is swept over $\{0, 0.10, 0.25, 0.50\}$. Since BFCL does not execute calls and its gold
answers assume no faults, this is a \emph{stress test}: it mimics common deployment case in
which an interface occasionally returns nothing and retrying is the right response. \rev{It measures
the penalty the scoring rule charges for recovery calls; whether repair rescues tasks that fail
without it is measured on ToolMaze, which executes every call (Appendix~\ref{app:onoff}).}

\begin{figure}[t]
\centering
\includegraphics[width=\linewidth]{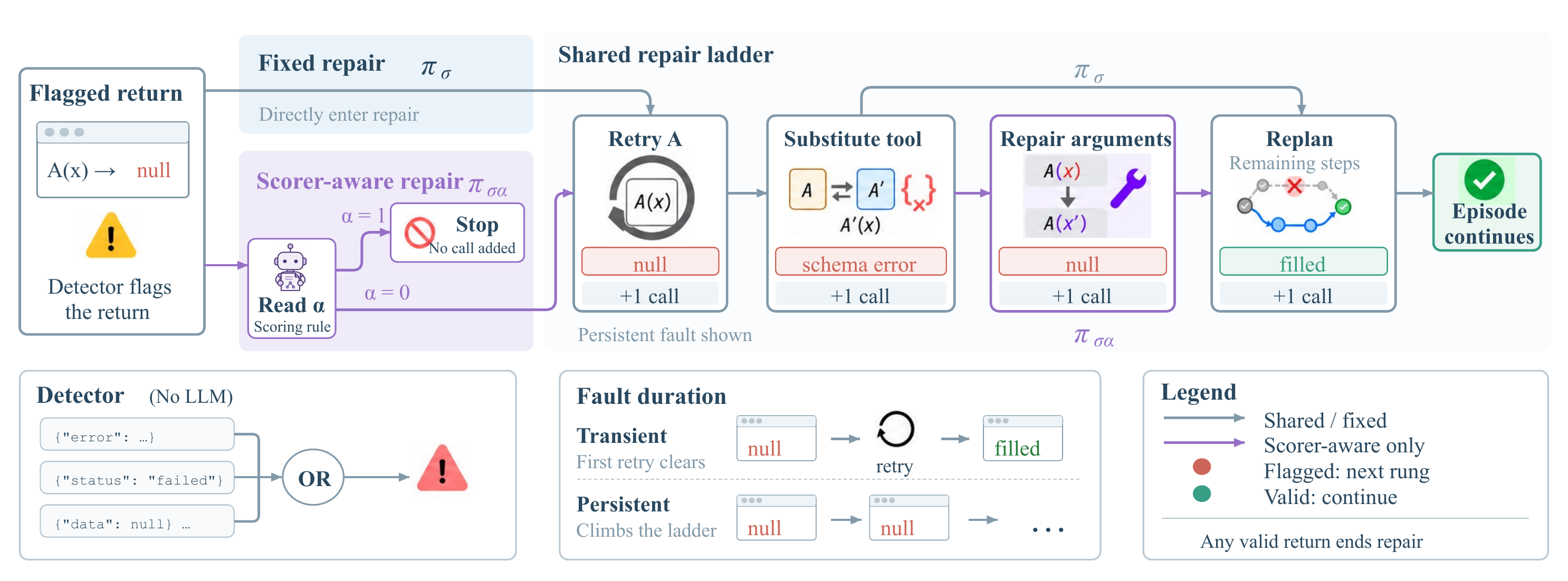}
\caption{The repair ladder on one flagged return. Each rung issues one more call and shows the return
it gets; a persistent fault, drawn here, climbs the ladder, while a transient one clears at the first
retry. $\pisig$ enters the ladder directly and skips the argument repair; $\pisiga$ reads $\abit$
first, stops at $\abit=1$, and otherwise takes every rung.}
\label{fig:ladder}
\vspace{-8pt}
\end{figure}

\noindent\textbf{Three configurations.}
A detector flags a return that carries an error key, a failure status, or only empty values; it
never consults the model.
\begin{itemize}[leftmargin=*, nosep]
  \item $\pisig$ (\emph{fixed repair}): re-issues the call, then substitutes a tool from the same
        name family, then replans the remaining steps. Each rung is decided by the return and the
        tool names alone, so no part of the repair can be tuned toward the result
        (Figure~\ref{fig:ladder}; Appendix~\ref{app:roster}).
  \item $\pisiga$ (\emph{scorer-aware}): reads $\abit$ first and does not repair when $\abit = 1$;
        otherwise it selects among the same rungs, plus an argument-repair rung, by ascending cost.
  \item \emph{Control}: the detector records which returns fail, but nothing is repaired.
\end{itemize}
Neither method is offered as a better recovery: a rule can only be caught penalizing repair
if something repairs, and $\pisig$ is the instrument that does. The control tests the alternative
explanation, since a loss would belong to faults rather than to scoring.
Each set of traces is scored twice, with the recovery calls \emph{counted} and with them
\emph{removed}; the only difference between the two is the rule.
\vspace{-10pt}
\subsection{How large is the loss, and whose is it?}
\label{sec:bit-results}

\noindent\textbf{It arises with published components.}
LangChain's reference agent with its built-in error-handling middleware \citep{langchain},
run unmodified on \texttt{deepseek-v4-pro} under the official checker, falls from $0.900$ to $0.775$, $0.5125$ and $0.2625$ as
$r$ grows, while its emitted calls rise by $93\%$, from $230$ to $444$. Each component is
reasonable on its own; composed, \rev{they turn repaired returns into failed episodes}. Our instrument
reproduces the pattern: counted, $\pisig$ falls from $0.950$ to $0.8125$, $0.525$ and $0.2625$
(Figure~\ref{fig:bit}), and on \texttt{kimi-k2.6} from $0.9375$ to $0.2625$
(Appendix~\ref{app:probe}).

\noindent\textbf{It belongs to the rule.}
With the recovery calls removed, the same traces score $0.950$ at every rate on both models, and
the control also holds at $0.950$: the faults did not make the task harder. At each rate the counted
score equals the removed score minus the episodes in which recovery triggered on an otherwise
correct episode, $76 - 11 = 65$, $76 - 34 = 42$ and $76 - 55 = 21$, with zero residual.
Proposition~\ref{prop:line1} makes this identity necessary, so it validates the instrument rather
than revealing a new effect; the removed score stays at $76$ of $80$, so recovery restores what the
fault took and nothing more. At $r = 0.50$, all $59$ episodes that triggered recovery are scored
wrong, $55$ of which would otherwise have been correct, and all $21$ that did not are scored
correct: under exact matching, any extra call fails the episode. A paired McNemar test gives
$p < 10^{-16}$ on both models (Appendix~\ref{app:probe}).

\begin{insight}
\textbf{The loss belongs to the rule, not to the task.} Identical traces fall from $0.950$ to
$0.2625$ when recovery calls are counted and lose nothing when they are removed, while a
recovery-off control is unaffected by the faults.
\end{insight}

\noindent\textbf{Reading $\abit$ is enough to decide.}
$\pisiga$ emits $233$ calls and scores $0.950$ at every rate, with traces identical to the
control's, so its value is measured without either of our repairs on the scale. Its gain is what the rule pays for not repairing, and a comparison that credits it convicts rule rather than method. However, never recovering is not the lesson: on a workload whose scorer reads only
the answer, never recovering scores $0.168$ against $0.622$ for always recovering. The two
workloads differ in more than $\abit$, so only the sign carries over: the same choice is right
under one rule and wrong under the other.

\begin{insight}
\textbf{The scoring rule, not the quality of recovery, decides whether recovery helps.} Under a
call-sensitive scorer the best policy is to read $\abit$ and decline, and the same choice fails
where only the answer is scored. Which method recovers best is a separate question, taken up in
Section~\ref{sec:rate}.
\end{insight}

\section{Does the Recommendation Depend on the Price?}
\label{sec:rate}
\vspace{-6pt}

\begin{figure}[t]
\centering
\includegraphics[width=\linewidth]{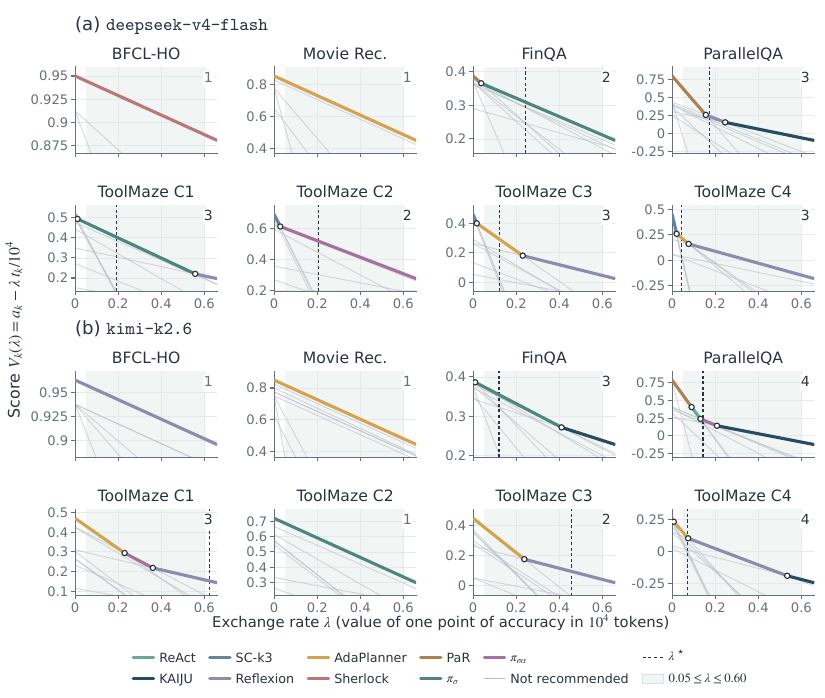}
\caption{Recommended method as the exchange rate varies, for nine methods under two models. Each panel
draws the line $V_k(\rate)$ of every method and colours the highest one at each price, with the
number of distinct recommended methods at its top right; circles mark where the recommendation
changes.}
\label{fig:env}
\vspace{-12pt}
\end{figure}

Where scorer reads only answers, an extra call costs tokens only, so which
method recovers best depends on what tokens are worth \citep{wang2024token,
mirzaei2026sample}. Proposition~\ref{prop:lamstar} says recommendation must change somewhere
between free and prohibitive tokens. It leaves two questions: does change fall at prices
we actually uses, and if so, why has the published metric not reported it?

\subsection{How can a price dependence be observed?}
\label{sec:rate-setup}

\noindent\textbf{Methods.}
Nine methods span the ways a repair decision can be made (Appendix~\ref{app:roster}). In three, the
model sits in the control flow at every step: ReAct \citep{yao2022react}, SC-k3, self-consistency at
$k{=}3$ \citep{wang2023selfconsistency}, and PaR, the plan-and-react hybrid of GeoAgentBench
\citep{geoagentbench}. On ToolMaze, the runs labelled SC-k3 are a second run of ReAct rather than
self-consistency, as their token counts in Table~\ref{tab:grid} show, and every count in this
section keeps them as a separate row. In two, the model is consulted only once a step has failed: Reflexion
\citep{shinn2023reflexion} and AdaPlanner \citep{sun2023adaplanner}. In three, a decidable
predicate over the trace triggers the repair: Sherlock's verification placement
\citep{ro2025sherlock} and our $\pisig$ and $\pisiga$ (Section~\ref{sec:bit-setup}). On ToolMaze,
$\pisig$ and $\pisiga$ send a return with two or more non-empty fields to a model call that judges
its consistency with the call, and that call starts $67$--$73\%$ of the steps they re-issue there
(Appendix~\ref{app:roster}). KAIJU
\citep{guerin2026kaiju} plans a full call graph once and never repairs, which fixes the floor.

\noindent\textbf{Benchmarks.}
The benchmarks are Movie Rec.\ and ParallelQA \citep{kim2024llmcompiler}, FinQA
\citep{chen2021finqa}, BFCL-HO, the $80$ held-out tasks of Section~\ref{sec:bit} under the official
AST checker \citep{patil2025bfcl}, and ToolMaze \citep{zhu2026toolmaze}. BFCL-HO is the only one
with $\abit=1$ on every task; the other four score the answer they define, a recommendation, a number, an entity
or a task outcome, and carry $\abit=0$, with two ToolMaze exceptions given below. ToolMaze contributes four complexity bands, C1 to C4, each
crossed with five injection modes: no fault, and an explicit or a silent fault, each transient or
persistent. One band under one injection mode is a
\emph{cell} of $100$ tasks, so ToolMaze has $20$ cells per model. The exceptions are the two C1
cells with a persistent fault: there ToolMaze's judge passes an episode only if, after the fault,
the agent calls no tool other than the faulted one, so a recovery call to another tool fails the
episode and these two cells carry $\abit=1$. A \emph{panel} is one benchmark or
band under one model, a column of Table~\ref{tab:grid} or of its counterpart for the second model:
eight per model, the four external benchmarks and ToolMaze's four complexity bands, sixteen in all,
and a band's panel averages its five cells. Across the
$50{,}050$ episodes, every method sees the same tasks, tool backends and fault schedule.

\noindent\textbf{The price window.}
We sweep $\rate$ over $[0.05,\,0.60]$, the \rev{interval} the published recovery-efficiency metric declares
and sweeps \rev{for its own cost weight}, with its main experiments at $0.5$ \citep{errres2026}; the interval is theirs, not ours.
At $\rate=0.05$ a percentage point of accuracy is worth $2000$ tokens per episode, and at $\rate=0.60$
only $167$, a factor of twelve apart. The window therefore spans deployments from one where a wrong
answer pays for a long repair to one where the same repair is billed against every request at
volume.

\begin{table}[t]
\caption{\textbf{Accuracy and tokens per episode for nine methods under \texttt{deepseek-v4-flash}.} Bold marks the best value. The two columns where $\lamst$ is undefined carry no bold: there the most accurate method is also the
cheapest. C1--C4 are ToolMaze's complexity bands. The second model is Table~\ref{tab:gridB} in Appendix~\ref{app:modelB}. On ToolMaze, the SC-k3 row comes from a second ReAct run (Section~\ref{sec:rate-setup}).}
\label{tab:grid}
\begin{center}
\small
\setlength{\tabcolsep}{5pt}
\begin{tabular}{l|cccc|cccc}
\toprule
& \multicolumn{4}{c|}{\textbf{External benchmarks}}
& \multicolumn{4}{c}{\textbf{ToolMaze bands}} \\
\cmidrule(lr){2-5}\cmidrule(lr){6-9}
\textbf{Method} & BFCL-HO & Movie Rec. & FinQA & ParallelQA & C1 & C2 & C3 & C4 \\
\midrule
\rowcolor{black!8} \multicolumn{1}{l|}{\textit{\textbf{accuracy}} $\uparrow$} & & & & & & & & \\
ReAct & 0.912 & 0.775 & 0.366 & 0.248 & 0.498 & 0.688 & 0.456 & 0.438 \\
SC-k3 & 0.912 & 0.775 & 0.369 & 0.434 & 0.502 & \textbf{0.692} & \textbf{0.460} & \textbf{0.452} \\
PaR & 0.863 & 0.650 & \textbf{0.386} & \textbf{0.796} & \textbf{0.518} & 0.664 & 0.444 & 0.422 \\
Reflexion & 0.950 & 0.850 & 0.361 & 0.434 & 0.350 & 0.358 & 0.264 & 0.204 \\
AdaPlanner & 0.950 & 0.850 & 0.375 & 0.389 & 0.444 & 0.594 & 0.416 & 0.296 \\
Sherlock & 0.950 & 0.850 & 0.366 & 0.363 & 0.272 & 0.270 & 0.134 & 0.056 \\
$\pi_\sigma$ (Ours) & 0.950 & 0.850 & 0.375 & 0.389 & 0.500 & 0.622 & 0.290 & 0.280 \\
$\pi_{\sigma\alpha}$ (Ours) & 0.950 & 0.825 & 0.366 & 0.407 & 0.476 & 0.628 & 0.262 & 0.272 \\
KAIJU & 0.950 & 0.850 & 0.290 & 0.301 & 0.152 & 0.168 & 0.054 & 0.056 \\
\midrule
\rowcolor{black!8} \multicolumn{1}{l|}{\textit{\textbf{tokens}} $\downarrow$} & & & & & & & & \\
ReAct & 2100 & 15610 & 4924 & 19312 & 19517 & 28193 & 35685 & 90253 \\
SC-k3 & 6158 & 48275 & 14777 & 96944 & 19155 & 27576 & 35946 & 92034 \\
PaR & 2850 & 17704 & 5743 & 34684 & 20805 & 28360 & 36815 & 90841 \\
Reflexion & 1055 & 6064 & 2715 & 11488 & 2323 & 2698 & 3609 & 5867 \\
AdaPlanner & 1054 & 6058 & 3385 & 15021 & 6177 & 7323 & 10207 & 17874 \\
Sherlock & 1052 & 6070 & 5742 & 27753 & 4369 & 4830 & 5521 & 8124 \\
$\pi_\sigma$ (Ours) & 1053 & 6064 & 2718 & 12761 & 5013 & 5448 & 8702 & 15808 \\
$\pi_{\sigma\alpha}$ (Ours) & 1054 & 6072 & 3002 & 12331 & 4687 & 5321 & 7855 & 14935 \\
KAIJU & 1053 & 6072 & \textbf{1789} & \textbf{6100} & \textbf{1926} & \textbf{2350} & \textbf{2794} & \textbf{4431} \\
\midrule
$\lamst$ & \textemdash & \textemdash & 0.244 & 0.173 & 0.194 & 0.208 & 0.122 & 0.045 \\
\bottomrule
\end{tabular}
\end{center}
\vspace{-15pt}
\end{table}

\subsection{Does the recommendation change at prices in use?}
\label{sec:rate-results}

\noindent\textbf{On most panels, it does.}
Before the price reaches the top of the window, the recommended method has changed on $11$ of the
$16$ panels (Figure~\ref{fig:env}). Resampling the tasks moves these counts little: their $95\%$ intervals are $[9, 12]$ and $[8, 11]$, and both rise when our two methods are removed from the pool (Appendix\ref{app:bootstrap}), which also repeats test on ToolMaze's 20 cells per model.

\noindent\textbf{The change point can be read off the table.}
Equation~\ref{eq:lamstar} needs two rows of Table~\ref{tab:grid} and no further episode. On every
panel where the recommendation changes, the first change falls at or below $\lamst$, as
Proposition~\ref{prop:lamstar} requires, and on ParallelQA the bound is close to tight
(Table~\ref{tab:lamstar}). $\lamst$ is undefined only where the most accurate method is also the
cheapest, $\kacc=\kcheap$: on BFCL-HO under either model and on Movie Rec.\ under
\texttt{deepseek-v4-flash}, the most accurate methods tie and the cheapest is among them, so no price
changes the recommendation.

\noindent\textbf{The recommendation can be chosen, and the choice has a price.}
Only a method on the upper-left edge of the accuracy--cost plane, where accuracy is high for its
cost, can be recommended at any price. In Figure~\ref{fig:layers}(c), three of the nine lines ever
reach the top; the other six methods are never recommended however tokens are priced. Formally,
$V_k(\rate)$ is linear in $(t_k,a_k)$ with \rev{non-negative} weight on cost, so $k$ is recommended at some
$\rate\ge0$ exactly when $(t_k,a_k)$ is a vertex of the panel's upper-left convex hull. \rev{These
vertices lie on the accuracy--cost Pareto frontier of \citet{kapoor2025agents}, which names the
methods that can be recommended; Proposition~\ref{prop:lamstar} bounds the price at which the
recommendation first leaves its most accurate method.} Most panels have
three or more such vertices (Appendix~\ref{app:bootstrap}), so declaring a price chooses among several
recommended methods without rerunning an episode. At each provider's list price, a percentage point of accuracy
is worth $578$ tokens per episode at ParallelQA's $\lamst$ and $2222$ at ToolMaze C4's, which on
\texttt{deepseek-v4-flash} is $\$0.23$ and $\$0.88$ per thousand episodes. Choosing the
recommendation therefore amounts to pricing a point of accuracy, a figure a deployment can accept or refuse
rather than a parameter to sweep.

\begin{insight}
\textbf{The recommendation depends on the price, and the results table says where.} Between free
tokens and \rev{a price of $0.60$}, the recommended method changes on $11$ of $16$ panels,
and $\lamst$, computed from two rows of the table, bounds the first change.
\end{insight}

\subsection{Why has the published metric not reported it?}
\label{sec:rate-ratio}

\noindent\textbf{Four metrics on one table disagree.}
Accuracy, accuracy per token, the ratio-normalized form \citep{errres2026} and
$V_k(0.2)$, all computed from the two columns of Table~\ref{tab:grid}, recommend\begin{wrapfigure}[16]{r}{0.6\linewidth}
\vspace{-8pt}
\centering
\includegraphics[width=\linewidth]{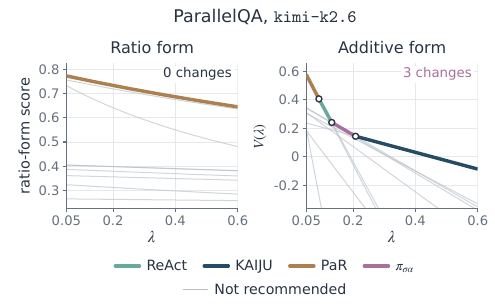}
\caption{The ratio-normalized metric recommends one method across whole window, while
additive form's recommendation changes three times.}
\label{fig:esv}
\end{wrapfigure} different methods
on most panels (Table~\ref{tab:four}). Of the four, only the ratio form is swept
across the window, so it is the one that could have reported the change.

\noindent\textbf{Its cost term can barely move a score \rev{inside its window}.}
The published metric puts cost in a denominator that varies over so narrow a range
that cost can hardly change the ranking. It divides accuracy by one plus the price times the method's
tokens as a share of a token ceiling. We set the ceiling to the panel's most expensive method,
the smallest ceiling that bounds every method and therefore the one under which the metric
moves most. The share never exceeds one and the published window stops at $0.60$, so the divisor
stays within $[1,1.60]$ and cost can shrink a score by at most a factor of $1.60$. Two methods can
therefore change places only if their accuracies are within a factor of $1.60$ of each other; on this
grid many pairs sit further apart, fixing their order at every price the metric sweeps. \rev{Converted
into a token price at the method it recommends (Appendix~\ref{app:calib}), the window tops out at a median of $0.121$ across
panels, against $0.60$ for the additive form, so inside it the recommendation changes on only $4$ of
$16$ panels.} Where its recommendation never changes, it is
mostly the method already recommended at zero cost (Figure~\ref{fig:esv}).

\noindent\textbf{Its \rev{window's} blind spot has a direction.}
The cheapest method is recommended somewhere in the window on more than twice as many panels under
the additive form as under the ratio form (Appendix~\ref{app:bootstrap}). The option a cost-constrained
deployment would pick is the one this \rev{window} is least able to name, and two deployments that price
tokens differently, and are owed different methods, receive the same answer. \rev{Matched to the same
token price, the two forms recommend the same method, except that at method $k$ the ratio form cannot
imply a price above $10^4 a_k/t_k$, a cap that binds on $4$ of $16$ panels; with its weight
unrestricted, it names the cheapest method on $7$ of $16$, the same count as the additive form
(Appendix~\ref{app:calib}).}

\vspace{-6pt}
\section{Related Work}
\label{sec:related}
\vspace{-6pt}
Tool-use benchmarks first scored an agent against a reference: BFCL matches the emitted calls with
gold calls \citep{patil2025bfcl}, and $\tau$-bench with its dual-control successor checks the state a
conversation leaves \citep{yao2024tau, barres2025tau2}. Later suites execute the calls, in analysis
pipelines \citep{geoagentbench} or under injected tool failures \citep{zhu2026toolmaze}, or diagnose
how tool use fails \citep{soni2026toolfailbench}. They supply the scoring rules this paper reads.

Recovery methods detect a failed step and spend computation on repair: Reflexion turns the error into
verbal feedback \citep{shinn2023reflexion}, AdaPlanner revises the plan \citep{sun2023adaplanner}, and
Sherlock places verifiers where errors are likely \citep{ro2025sherlock}. Repair can cost more than it
returns, since intrinsic self-correction can degrade reasoning \citep{huang2024selfcorrect} and
repeated sampling beats reflection at equal token cost \citep{mirzaei2026sample}. Both results locate
the loss inside the method; ours sits outside it, in the rule that scores the trace.

Cost-aware evaluation is established: accuracy alone cannot identify progress
\citep{kapoor2025agents}, and agents two points apart in accuracy can be nine times apart in cost
\citep{kapoor2026hal}. Closest to this paper, ERR--ES sweeps an explicit cost weight over
$[0.05,\,0.60]$ in a ratio-normalized efficiency score, reporting an additive score beside it without
analysing it \citep{errres2026}. The weight and the window are theirs. We show that the
recommendation already changes inside that window, \rev{which the ratio form maps to low token prices}, that a
call-counting rule removes score in a way no cost term expresses, and that a bound on where the
recommendation first changes follows from two columns already printed.
\vspace{-6pt}
\section{Limitations}
\label{sec:limits}
\vspace{-6pt}
First, the measurement at $\abit=1$ rests on one benchmark family, because among the five only BFCL
scores an episode by comparing emitted calls against gold calls. How far the penalty reaches is
therefore settled by reading the other scoring rules rather than running them, which the
\rev{classification in Table~\ref{tab:census}} does and any benchmark author can repeat for a suite not covered here.

Second, the exchange rate is swept here rather than declared. A sweep shows where a ranking is
fragile; a declaration says which method to run and needs a price rule fixed outside the
comparison, since a reporter-chosen weight is the degree of freedom this paper studies.
Supplying that rule turns the reordering point from a diagnostic into a prescription, and the
variable it needs is a per-token price pinned before reading the accuracy and cost columns.
\vspace{-6pt}
\section{Conclusion}
\label{sec:conclusion}
\vspace{-6pt}
Both coordinates of a recovery evaluation can be read before running an episode. Whether a scoring
rule charges for emitted calls is stated in the rule itself, and the weight at which a
reported ranking turns over follows from the accuracy and cost columns a comparison already
prints. A comparison leaving both implicit has not measured the methods alone, and its ranking says
as much about the evaluation as about them. \rev{A recovery comparison should therefore state its
success criterion and cost preference explicitly: (1)~the scoring rule's $\abit$, read from its code,
and scores with the recovery calls removed where $\abit = 1$; (2)~the token price it assumes, or
$\lamst$ computed from its own results table.} What this asks of a recovery comparison is a
declaration rather than another metric: what counts as success, and what success is worth against
cost.

\newpage
\bibliography{iclr2027_conference}
\bibliographystyle{iclr2027_conference}

\newpage
\appendix
\counterwithin{table}{section}  %
\section{Proofs}
\label{app:proofs}

\begin{proof}[Proof of Proposition~\ref{prop:line1}]
\emph{Step 1: every appended call is already saturated in $C_0$.}
Since $C(x) = C_0(x) + \Delta(x)$, the condition $C \cap G = C_0 \cap G$ reads
\begin{equation*}
  \min\{C_0(x) + \Delta(x),\, G(x)\} \;=\; \min\{C_0(x),\, G(x)\}
  \qquad \text{for every call } x.
\end{equation*}
Fix $x$ with $\Delta(x) > 0$ and suppose, for contradiction, that $C_0(x) < G(x)$, i.e.\
$C_0(x) + 1 \le G(x)$. Then
\begin{align*}
  \min\{C_0(x) + \Delta(x),\, G(x)\}
  &\;\ge\; \min\{C_0(x) + 1,\, G(x)\} && \text{(since $\Delta(x) \ge 1$)} \\
  &\;=\; C_0(x) + 1                    && \text{(since $C_0(x) + 1 \le G(x)$)} \\
  &\;>\; C_0(x) \;=\; \min\{C_0(x),\, G(x)\}, && \text{(since $C_0(x) < G(x)$)}
\end{align*}
which contradicts the condition. Hence $C_0(x) \ge G(x)$ whenever $\Delta(x) > 0$.

\emph{Step 2: each appended call is an extra call.}
For $x$ with $\Delta(x) > 0$, Step~1 gives $C_0(x) - G(x) \ge 0$, so both positive parts below
can be dropped:
\begin{align*}
  (C - G)(x)
  &\;=\; \max\{C_0(x) + \Delta(x) - G(x),\, 0\} \\
  &\;=\; \big(C_0(x) - G(x)\big) + \Delta(x) \\
  &\;=\; \max\{C_0(x) - G(x),\, 0\} + \Delta(x)
   \;=\; (C_0 - G)(x) + \Delta(x).
\end{align*}
For $x$ with $\Delta(x) = 0$ we have $C(x) = C_0(x)$, so $(C - G)(x) = (C_0 - G)(x) + \Delta(x)$
holds trivially.

\emph{Step 3: counting.}
Summing the identity of Step~2 over all calls,
\begin{equation*}
  u(C,G) \;=\; \sum_x (C - G)(x)
  \;=\; \sum_x (C_0 - G)(x) + \sum_x \Delta(x)
  \;=\; u(C_0,G) + \lvert \Delta \rvert,
\end{equation*}
while the condition gives directly
\begin{equation*}
  m(C,G) \;=\; \lvert C \cap G \rvert \;=\; \lvert C_0 \cap G \rvert \;=\; m(C_0,G).
\end{equation*}

\emph{Step 4: the score cannot increase.}
Since $h$ is non-increasing in its second argument and $\lvert \Delta \rvert > 0$,
\begin{align*}
  s(C,G)
  &\;=\; h\big(m(C,G),\, u(C,G)\big) \\
  &\;=\; h\big(m(C_0,G),\, u(C_0,G) + \lvert \Delta \rvert\big) && \text{(Step 3)} \\
  &\;\le\; h\big(m(C_0,G),\, u(C_0,G)\big) \;=\; s(C_0,G).
\end{align*}

\emph{Step 5: the case $C_0 = G$.}
The condition holds, since for every $x$
\begin{equation*}
  \min\{G(x) + \Delta(x),\, G(x)\} \;=\; G(x) \;=\; \min\{G(x),\, G(x)\}.
\end{equation*}
By Step~3,
\begin{equation*}
  u(C_0,G) \;=\; u(G,G) \;=\; 0,
  \qquad
  u(C,G) \;=\; 0 + \lvert \Delta \rvert \;>\; 0 .
\end{equation*}
Because $u(C,G) > 0$, $C$ contains a call in excess of $G$, so $C \neq G$. Exact matching
therefore gives
\begin{equation*}
  s(C_0,G) \;=\; \mathbf{1}[G = G] \;=\; 1,
  \qquad
  s(C,G) \;=\; \mathbf{1}[C = G] \;=\; 0 .
\end{equation*}
\end{proof}

\begin{proof}[Proof of Proposition~\ref{prop:lamstar}]
Write $a_{\max} \coloneqq \max_k a_k$ and $t_{\min} \coloneqq \min_k t_k$. For any method $k$,
\begin{equation*}
  V_{\kacc}(\rate) - V_k(\rate) \;=\; \big(a_{\kacc} - a_k\big) \;+\; \rate \, \frac{t_k - t_{\kacc}}{10^4}.
\end{equation*}

\emph{Case $\kacc = \kcheap$.} Then $a_{\kacc} = a_{\max} \ge a_k$ and $t_{\kacc} = t_{\min} \le t_k$
for every $k$, so for $\rate \ge 0$ both terms are non-negative and $\kacc$ maximizes $V_k(\rate)$
for every $\rate \ge 0$.

\emph{Case $\kacc \neq \kcheap$.} Where several methods tie for the lowest cost, $\kcheap$ is taken
to be the most accurate of them, so $\kcheap = \kacc$ whenever $\kacc$ is among the cheapest. Hence
$\kacc$ is not among them, and $t_{\kcheap} = t_{\min} < t_{\kacc}$. Moreover $a_{\kcheap} < a_{\max} = a_{\kacc}$:
otherwise $\kcheap$ would be a most accurate method cheaper than $\kacc$, contradicting the
definition of $\kacc$. Hence
\begin{equation*}
  V_{\kcheap}(\rate) - V_{\kacc}(\rate)
  \;=\; -\big(a_{\kacc} - a_{\kcheap}\big) \;+\; \rate \, \frac{t_{\kacc} - t_{\kcheap}}{10^4},
\end{equation*}
which, since $t_{\kacc} - t_{\kcheap} > 0$, is non-negative if and only if $\rate \ge \lamst$.
For every such $\rate$, $\kcheap$ scores at least as high as $\kacc$, so $\kacc$ is not the sole
maximizer.
\end{proof}

\section{Per-rate values of the Section~\ref{sec:bit} experiment, both models}
\label{app:probe}

The appendices call the fault-injection experiment of Section~\ref{sec:bit} the \rev{\emph{stress test}, as that section does}.
Section~\ref{sec:bit} reports its two scorings at four injection rates on the first model;
Table~\ref{tab:probe} gives both models. The \emph{counted} scoring admits the recovery calls to the comparison against the
gold answer, and the \emph{removed} scoring drops them from the same traces before the checker sees
them, so the two columns of a row are one execution read twice and differ in nothing else. Accuracy is over
the $80$ held-out tasks, so a cell moves in steps of $0.0125$.

\begin{table}[h]
\caption{Accuracy of the \rev{stress test} on its $80$ tasks at each injection rate, with the recovery calls counted
and removed. The two halves of a row score one execution twice.}
\label{tab:probe}
\begin{center}
\small
\setlength{\tabcolsep}{5.5pt}
\begin{tabular}{l|cccc|cccc}
\toprule
& \multicolumn{4}{c|}{\textbf{counted}} & \multicolumn{4}{c}{\textbf{removed}} \\
\cmidrule(lr){2-5}\cmidrule(lr){6-9}
& $r{=}0$ & $0.10$ & $0.25$ & $0.50$ & $r{=}0$ & $0.10$ & $0.25$ & $0.50$ \\
\midrule
\multicolumn{9}{@{}l}{\texttt{deepseek-v4-flash}} \\
$\pisig$   & 0.9500 & 0.8125 & 0.5250 & 0.2625 & 0.9500 & 0.9500 & 0.9500 & 0.9500 \\
$\pisiga$  & 0.9500 & 0.9500 & 0.9500 & 0.9500 & 0.9500 & 0.9500 & 0.9500 & 0.9500 \\
control    & 0.9500 & 0.9500 & 0.9500 & 0.9500 & 0.9500 & 0.9500 & 0.9500 & 0.9500 \\
\midrule
\multicolumn{9}{@{}l}{\texttt{kimi-k2.6}} \\
$\pisig$   & 0.9375 & 0.8000 & 0.5125 & 0.2625 & 0.9500 & 0.9500 & 0.9500 & 0.9500 \\
$\pisiga$  & 0.9625 & 0.9250 & 0.9625 & 0.9500 & 0.9625 & 0.9250 & 0.9625 & 0.9500 \\
control    & 0.9625 & 0.9625 & 0.9625 & 0.9375 & 0.9625 & 0.9625 & 0.9625 & 0.9375 \\
\bottomrule
\end{tabular}
\end{center}
\end{table}

\noindent Three readings survive the change of model. The counted scoring takes $\pisig$ from $0.95$
to $0.2625$ on the first and from $0.9375$ to $0.2625$ on the second. With the calls removed, $\pisig$
holds at $0.9500$ on both, at every rate, so the method solves the same $76$ of $80$ tasks throughout and
the whole movement in the counted column belongs to the rule. And $\pisiga$'s two columns are equal
by construction rather than by measurement, because a method that declines to repair leaves no
recovery call to remove.

\paragraph{How firm the collapse is.} The two scorings read the same traces, so their comparison is
paired, and at every rate the discordant episodes fall on one side only: no episode is scored
correct with the calls counted and wrong with them removed. There are $11$, $34$ and $55$ discordant
episodes on the first model and $12$, $35$ and $55$ on the second at $r=0.10$, $0.25$ and $0.50$,
which are the identities of Section~\ref{sec:bit}, and a two-sided exact McNemar test on them gives
$p$ below $10^{-3}$, $10^{-9}$ and $10^{-16}$ on both models.

\paragraph{Where the loss comes from.} $\pisig$ emits $233$, $248$, $283$ and $334$ calls on the first
model and $235$, $249$, $281$ and $338$ on the second, so the collapse arrives together with a rise
of $43\%$ and $44\%$ in emitted calls. $\pisiga$ emits $233$ at every rate on the first model, the
same $233$ the control emits, which is the byte-identical trace Section~\ref{sec:bit} relies on; on
the second it emits $229$, $237$, $230$ and $234$ against the control's $231$, $230$, $230$ and $235$.
LangChain's reference agent in Section~\ref{sec:bit-results} shows the same pattern with a published
implementation:
it scores $0.900$, $0.775$, $0.5125$ and $0.2625$ while its emitted calls rise by $93\%$, from $230$ to
$444$.

\paragraph{How much two runs differ.} The control and $\pisig$ with recovery suppressed at generation
time are two separately executed recovery-off configurations. They agree on $320$ of $320$ episode
outcomes on the first model and $314$ of $320$ on the second, and the suppressed run reproduces the
rescored line, at $0.9500$ on every rate for the first model and within one episode of it for the
second, so the flat line is not an artifact of how calls are removed from a trace. The same scale
of variation places the second model's $\pisiga$ and control rows within two episodes of $0.95$,
inside the $95\%$ Wilson interval of $[0.878,\,0.980]$ for $76$ of $80$.

\begin{revblock}
\paragraph{How the $50{,}050$ episodes add up.} The grid of Section~\ref{sec:rate} has $2{,}585$
tasks per model: $80$ on BFCL-HO, $40$ on Movie Rec., $352$ on FinQA, $113$ on ParallelQA and
$2{,}000$ on ToolMaze. Nine methods on two models make $46{,}530$ episodes. The stress test adds
$3{,}520$: $\pisig$ and $\pisiga$ at four injection rates, with recovery executed or suppressed at
generation, on two models and $80$ tasks ($2{,}560$); the control at four rates on two models ($640$);
and LangChain's reference agent at four rates ($320$). Together they make $50{,}050$.
\end{revblock}

\section{Method roster and detector rates}
\label{app:roster}

Table~\ref{tab:roster} lists the nine methods of Section~\ref{sec:rate}, grouped as they are there
by what decides a repair.

\begin{table}[h]
\caption{The nine methods and what each does on a failed step, grouped by what decides the repair.}
\label{tab:roster}
\begin{center}
\small
\setlength{\tabcolsep}{6pt}
\begin{tabular}{ll}
\toprule
\textbf{method} & \textbf{what it does on a failed step} \\
\midrule
\multicolumn{2}{@{}l}{\textit{the model is in the control flow at every step}} \\
ReAct           & re-plans from the transcript after each observation \citep{yao2022react} \\
SC-k3           & samples three trajectories and votes \citep{wang2023selfconsistency}; on ToolMaze, a second ReAct run \\
PaR             & one planning call, then a ReAct-style executor \citep{geoagentbench} \\
\addlinespace[2pt]
\multicolumn{2}{@{}l}{\textit{the model is consulted once a step has failed}} \\
Reflexion       & turns the error into verbal feedback for the retry \citep{shinn2023reflexion} \\
AdaPlanner      & revises the plan rather than the step \citep{sun2023adaplanner} \\
\addlinespace[2pt]
\multicolumn{2}{@{}l}{\textit{a decidable predicate over the trace decides}} \\
Sherlock        & verifies a clean step, re-issues on a failed check \citep{ro2025sherlock} \\
$\pisig$        & the fixed ladder of Section~\ref{sec:bit} \\
$\pisiga$       & the same ladder, entered only where $\abit=0$ \\
\addlinespace[2pt]
\multicolumn{2}{@{}l}{\textit{no repair}} \\
KAIJU           & its scheduler alone: plans a full call graph once, then executes it \citep{guerin2026kaiju} \\
\bottomrule
\end{tabular}
\end{center}
\end{table}

\paragraph{What enters the comparison.} Each third-party method enters through the component that
decides a repair, which is the object this paper evaluates. PaR is ported from its released code with
its prompts intact. KAIJU contributes its plan-execute scheduler, the part of the published system
that fixes the call graph before execution, and Sherlock its verification placement; neither
component has a runnable public implementation, so both are rebuilt from their papers inside the
shared harness. ReAct, self-consistency, Reflexion and AdaPlanner are reimplemented from their papers,
and the official ReAct implementation is also run as LangChain's reference agent in Section~\ref{sec:bit-results}.

\paragraph{What every method shares.} Within a model, all nine methods run on the same tasks, the same
tool backends and the same fault schedule, with the same decoding temperature ($0.2$ on
\texttt{deepseek-v4-flash}, $0.6$ on \texttt{kimi-k2.6}), extended reasoning disabled, and the same
output cap per model call ($1000$ tokens on the \rev{stress test} and the four external benchmarks, $4096$ on
ToolMaze, where every method also has the same limit of $25$ rounds). The token column counts input
and output tokens as the provider reports them, summed over every model call an episode makes, so a
repair's re-prompt and a reflection pass are both charged to the method that made them. No episode
is dropped from any panel, so every method is scored on the full task set.

\paragraph{How often the detector reads a repairable failure.} Write $f_\sigma$ for the fraction of
triggers that land on an episode which would have scored correct anyway. It depends on the
workload as much as on the detector. On the \rev{stress test} it is $0.932$ and
$0.915$ for the two models at $r=0.50$, because emptying a return cannot itself change an answer
that the checker reads off the emitted calls; on ToolMaze it is $0.074$ and $0.053$, because there
a fault does change the outcome. The \rev{stress test's} high value is why the penalty dominates there: almost
every repair is spent on an episode that needed none. Appendix~\ref{app:decomposition} prices both
cases.

\paragraph{Which path starts a repair on ToolMaze.} On ToolMaze, a return with fewer than two
non-empty fields besides its status goes to the predicate of Section~\ref{sec:bit-setup}, and any
other return to the model call of Section~\ref{sec:rate-setup}. That call starts $67.9\%$ and
$67.4\%$ of the steps that $\pisig$ and $\pisiga$ re-issue under \texttt{deepseek-v4-flash}, and
$70.3\%$ and $72.6\%$ under \texttt{kimi-k2.6}.

\section{The second model's grid and the counts panel by panel}
\label{app:modelB}

Table~\ref{tab:gridB} is the second model's grid, laid out as Table~\ref{tab:grid}.
Tables~\ref{tab:lamstar} and~\ref{tab:four} then give, panel by panel, the quantities behind
Sections~\ref{sec:rate-results} and~\ref{sec:rate-ratio}, so that each count those
sections report can be read off a row. Both are computed exactly from the two columns of the
grids, by the same code that draws Figure~\ref{fig:env}.

\begin{table}[t]
\caption{\textbf{Accuracy and tokens per episode for nine methods under \texttt{kimi-k2.6}.} Arrows give the direction of better and bold marks the best value in a column.
The column where $\lamst$ is undefined carries no bold: there the most accurate method is also the
cheapest, so the recommendation is fixed by a tie rather than by any price.
Rows are grouped by what decides the repair, in the order Section~\ref{sec:rate} introduces them.
C1--C4 are ToolMaze's complexity bands, each an unweighted mean over five injection modes at $100$
tasks per mode; the external columns carry $80$, $40$, $352$ and $113$ tasks. The first model is Table~\ref{tab:grid}.}
\label{tab:gridB}
\begin{center}
\small
\setlength{\tabcolsep}{5pt}
\begin{tabular}{l|cccc|cccc}
\toprule
& \multicolumn{4}{c|}{\textbf{External benchmarks}}
& \multicolumn{4}{c}{\textbf{ToolMaze bands}} \\
\cmidrule(lr){2-5}\cmidrule(lr){6-9}
\textbf{Method} & BFCL-HO & Movie Rec. & FinQA & ParallelQA & C1 & C2 & C3 & C4 \\
\midrule
\rowcolor{black!8} \multicolumn{1}{l|}{\textit{\textbf{accuracy}} $\uparrow$} & & & & & & & & \\
ReAct & 0.938 & 0.750 & 0.378 & 0.770 & 0.266 & 0.548 & 0.360 & 0.230 \\
SC-k3 & 0.938 & 0.750 & 0.375 & 0.770 & 0.264 & 0.570 & 0.354 & 0.240 \\
PaR & 0.938 & 0.625 & 0.352 & \textbf{0.788} & 0.302 & 0.578 & 0.376 & \textbf{0.262} \\
\rule{0pt}{2.75ex}Reflexion & 0.963 & 0.800 & 0.381 & 0.363 & 0.310 & 0.332 & 0.264 & 0.152 \\
AdaPlanner & 0.963 & \textbf{0.850} & 0.389 & 0.389 & \textbf{0.470} & 0.616 & \textbf{0.450} & 0.250 \\
\rule{0pt}{2.75ex}Sherlock & 0.963 & 0.775 & \textbf{0.392} & 0.327 & 0.232 & 0.262 & 0.048 & 0.024 \\
$\pi_\sigma$ (Ours) & 0.938 & 0.775 & 0.389 & 0.407 & 0.424 & \textbf{0.722} & 0.278 & 0.190 \\
$\pi_{\sigma\alpha}$ (Ours) & 0.938 & 0.825 & 0.372 & 0.407 & 0.426 & 0.668 & 0.298 & 0.150 \\
\rule{0pt}{2.75ex}KAIJU & 0.963 & 0.750 & 0.344 & 0.265 & 0.116 & 0.172 & 0.048 & 0.042 \\
\midrule
\rowcolor{black!8} \multicolumn{1}{l|}{\textit{\textbf{tokens}} $\downarrow$} & & & & & & & & \\
ReAct & 1894 & 25461 & 4742 & 40235 & 7847 & 11017 & 14372 & 34764 \\
SC-k3 & 5634 & 76832 & 14217 & 114922 & 7883 & 10979 & 14229 & 34448 \\
PaR & 2581 & 26273 & 6642 & 42191 & 8245 & 11441 & 14986 & 35256 \\
\rule{0pt}{2.75ex}Reflexion & 1008 & 6386 & 2659 & 11592 & 2519 & 2734 & 3766 & 6443 \\
AdaPlanner & 1031 & 6180 & 3327 & 15921 & 7646 & 8173 & 11587 & 19628 \\
\rule{0pt}{2.75ex}Sherlock & 1009 & \textbf{6127} & 5790 & 28854 & 4674 & 5192 & 5938 & 8564 \\
$\pi_\sigma$ (Ours) & 1014 & 6162 & 2863 & 13075 & 6509 & 6445 & 9559 & 17044 \\
$\pi_{\sigma\alpha}$ (Ours) & 1015 & 6171 & 2867 & 12687 & 5732 & 6213 & 9404 & 15533 \\
\rule{0pt}{2.75ex}KAIJU & 1010 & 6134 & \textbf{1757} & \textbf{5886} & \textbf{1975} & \textbf{2387} & \textbf{2785} & \textbf{4384} \\
\midrule
$\lamst$ & \textemdash & 14.118 & 0.120 & 0.144 & 0.624 & 1.355 & 0.457 & 0.071 \\
\bottomrule
\end{tabular}
\end{center}
\end{table}

\begin{table}[h]
\caption{Where the recommendation changes, panel by panel. $\kacc$ is the cheapest of the most
accurate methods and $\kcheap$ the cheapest method overall; the first change is the smallest price at
which the recommendation changes, and the last column lists the recommended methods across
$[0.05,\,0.60]$ in order. Where $\kacc=\kcheap$, $\lamst$ is undefined. On every panel where it is
defined and the recommendation changes, the first change falls at or below $\lamst$, as
Proposition~\ref{prop:lamstar} requires.}
\label{tab:lamstar}
\begin{center}
\small
\setlength{\tabcolsep}{4pt}
\begin{tabular}{lccccl}
\toprule
\textbf{Panel} & $\kacc$ & $\kcheap$ & $\lamst$ & \textbf{first change} & \textbf{recommended across the window} \\
\midrule
\multicolumn{6}{@{}l}{\texttt{deepseek-v4-flash}} \\
BFCL-HO & Sherlock & Sherlock & \textemdash & \textemdash & Sherlock \\
Movie Rec. & AdaPlanner & AdaPlanner & \textemdash & \textemdash & AdaPlanner \\
FinQA & PaR & KAIJU & 0.244 & 0.038 & $\pisig$ \\
ParallelQA & PaR & KAIJU & 0.173 & 0.156 & PaR\,$\to$\,Reflexion\,$\to$\,KAIJU \\
ToolMaze~C1 & PaR & KAIJU & 0.194 & 0.011 & $\pisig$\,$\to$\,Reflexion \\
ToolMaze~C2 & SC-k3 & KAIJU & 0.208 & 0.029 & $\pisiga$ \\
ToolMaze~C3 & SC-k3 & KAIJU & 0.122 & 0.017 & AdaPlanner\,$\to$\,Reflexion \\
ToolMaze~C4 & SC-k3 & KAIJU & 0.045 & 0.021 & AdaPlanner\,$\to$\,Reflexion \\
\midrule
\multicolumn{6}{@{}l}{\texttt{kimi-k2.6}} \\
BFCL-HO & Reflexion & Reflexion & \textemdash & \textemdash & Reflexion \\
Movie Rec. & AdaPlanner & Sherlock & 14.118 & \textemdash & AdaPlanner \\
FinQA & Sherlock & KAIJU & 0.120 & 0.010 & $\pisig$\,$\to$\,KAIJU \\
ParallelQA & PaR & KAIJU & 0.144 & 0.090 & PaR\,$\to$\,ReAct\,$\to$\,$\pisiga$\,$\to$\,KAIJU \\
ToolMaze~C1 & AdaPlanner & KAIJU & 0.624 & 0.230 & AdaPlanner\,$\to$\,$\pisiga$\,$\to$\,Reflexion \\
ToolMaze~C2 & $\pisig$ & KAIJU & 1.355 & \textemdash & $\pisig$ \\
ToolMaze~C3 & AdaPlanner & KAIJU & 0.457 & 0.238 & AdaPlanner\,$\to$\,Reflexion \\
ToolMaze~C4 & PaR & KAIJU & 0.071 & 0.008 & AdaPlanner\,$\to$\,Reflexion\,$\to$\,KAIJU \\
\bottomrule
\end{tabular}
\end{center}
\end{table}

Table~\ref{tab:lamstar} carries Section~\ref{sec:rate-results}. $\lamst$ is undefined on three
panels and defined on thirteen. On the eleven where it is defined and the recommendation changes,
the first change falls at or below $\lamst$ in every case, and on ParallelQA under the first model
the bound is nearly tight, $0.156$ against $0.173$. On the other two, Movie Rec.\ and ToolMaze~C2
under the second model, $\lamst$ is $14.118$ and $1.355$, so the recommendation holds across the
plotted range. Counting the arrows in the last column gives the $14$ changes of recommendation
inside the window, and the $9$ rows with more than one name are the panels whose recommendation
changes there.

\begin{table}[h]
\caption{The method each of the four metrics of Section~\ref{sec:rate-ratio} recommends, panel by
panel. The ratio form is evaluated at $\rate=0.5$, the published metric's own setting, and every
metric breaks ties toward the cheaper method. The four recommend the same method on four of the
sixteen rows.}
\label{tab:four}
\begin{center}
\small
\setlength{\tabcolsep}{6pt}
\begin{tabular}{lcccc}
\toprule
\textbf{Panel} & \textbf{accuracy} & \textbf{accuracy per token} & \textbf{ratio form} & $V_k(0.2)$ \\
\midrule
\multicolumn{5}{@{}l}{\texttt{deepseek-v4-flash}} \\
BFCL-HO & Sherlock & Sherlock & Sherlock & Sherlock \\
Movie Rec. & AdaPlanner & AdaPlanner & AdaPlanner & AdaPlanner \\
FinQA & PaR & KAIJU & $\pisig$ & $\pisig$ \\
ParallelQA & PaR & KAIJU & PaR & Reflexion \\
ToolMaze~C1 & PaR & Reflexion & $\pisig$ & $\pisig$ \\
ToolMaze~C2 & SC-k3 & Reflexion & $\pisiga$ & $\pisiga$ \\
ToolMaze~C3 & SC-k3 & Reflexion & AdaPlanner & AdaPlanner \\
ToolMaze~C4 & SC-k3 & Reflexion & SC-k3 & Reflexion \\
\midrule
\multicolumn{5}{@{}l}{\texttt{kimi-k2.6}} \\
BFCL-HO & Reflexion & Reflexion & Reflexion & Reflexion \\
Movie Rec. & AdaPlanner & AdaPlanner & AdaPlanner & AdaPlanner \\
FinQA & Sherlock & KAIJU & $\pisig$ & $\pisig$ \\
ParallelQA & PaR & KAIJU & PaR & $\pisiga$ \\
ToolMaze~C1 & AdaPlanner & Reflexion & AdaPlanner & AdaPlanner \\
ToolMaze~C2 & $\pisig$ & Reflexion & $\pisig$ & $\pisig$ \\
ToolMaze~C3 & AdaPlanner & Reflexion & AdaPlanner & AdaPlanner \\
ToolMaze~C4 & PaR & Reflexion & AdaPlanner & Reflexion \\
\bottomrule
\end{tabular}
\end{center}
\end{table}

Table~\ref{tab:four} carries Section~\ref{sec:rate-ratio}. The four metrics recommend more than one
method on $12$ of the $16$ rows, two or three distinct methods where they disagree. The four rows on
which they agree are the two BFCL-HO panels and the two Movie Rec.\ panels, and on each of them
Table~\ref{tab:lamstar} finds no price inside the window that changes the recommendation: the metrics
agree only where the exchange rate has nothing to decide.

\section{The three-factor decomposition}
\label{app:decomposition}

Section~\ref{sec:form} reads a comparison through two inputs, $\abit$ and $\rate$, because the paper
measures two columns. Splitting
the change in reported value from a single repair into three terms shows why nothing else on the
evaluation side is needed, and why the penalty dominates the \rev{stress test}:
\begin{equation}
\Delta V_k \;=\; \underbrace{(1-f_\sigma)\,W_k\,v}_{\text{upside}}
             \;-\; \underbrace{\rate\,c_k/10^4}_{\text{cost}}
             \;-\; \underbrace{f_\sigma\,\abit\,\mathbf{1}[\Delta_k\neq\emptyset]\,m}_{\text{damage}},
\label{eq:decomp}
\end{equation}
\begin{equation*}
W_k \;=\; \sum_{c} p(F_c\mid\sigma,E^{-})\,P(\text{cure}\mid k,F_c).
\end{equation*}
Here $f_\sigma$ is the fraction of triggers that land on an episode which would have scored correct
anyway (Appendix~\ref{app:roster}), $E^{-}$ is the complementary event that it would have scored
wrong, $v$ is the value of turning such an episode right, $c_k$ the tokens $k$'s repair adds,
$\Delta_k$ the calls it adds as in Section~\ref{sec:form}, and $m$ the score a counting rule removes
once $\Delta_k$ is non-empty. $W_k$ averages the ladder's cure rate over the fault classes $F_c$ a
trigger could be reporting.

The evaluation enters through exactly two symbols, $\abit$ in the damage term and $\rate$ in the
cost term; every other quantity belongs to the method or to the workload. That is the sense in which
$\abit$ and $\rate$ suffice, and it is why Equation~\ref{eq:winner} indexes the recommended method by
$(\abit,\rate)$ alone.

The first factor is the one an intuition drops. A repair is worth something only on an episode that
would otherwise have scored wrong, so the upside is priced on the $1-f_\sigma$ share of triggers and
not on all of them. Ignoring the factor overstates the upside by $1/(1-f_\sigma)$. On the \rev{stress test} the
multiplier is exact rather than approximate, because $f_\sigma$ is a ratio of episode counts: $11/12$,
$34/35$ and $55/59$ at the three rates give $12$, $35$ and $14.75$.

The bit enters multiplicatively, so where $\abit=0$ the damage term is identically zero whatever the
repair emits, and where $\abit=1$ it is charged on the same $f_\sigma$ share the upside is denied.
That is the asymmetry Section~\ref{sec:bit} measures. On the \rev{stress test}, $f_\sigma$ near one leaves almost
no upside and puts almost all the mass on damage. On ToolMaze the scorer reads the answer alone, so
the damage term vanishes, and with $f_\sigma$ at $0.074$ and $0.053$ nearly every trigger lands where
a repair can win.

The decomposition is an accounting of Equation~\ref{eq:winner}, not a model fitted to the data.
Every claim in Sections~\ref{sec:bit} and~\ref{sec:rate} is stated on the two measured columns, and
$v$, $m$ and $W_k$ reach those columns only through the accuracy and the tokens each method records,
which is why the paper's conclusions need no estimate of them.

\section{Paired-bootstrap support for the counts of Section~\ref{sec:rate}}
\label{app:bootstrap}

Section~\ref{sec:rate} states its findings as counts over panels and cells. Each count is computed
from means over $40$ to $500$ episodes, so this appendix redraws the tasks and asks how far the counts
move. Every resample is paired: one set of resampled task indices serves every method in a panel, so
two methods are always compared on the same tasks.

\paragraph{The panel counts.} Each resample redraws the tasks of all sixteen panels, independently
across panels, $1000$ times. ToolMaze's five injection modes stay attached to their task, so a band
remains a mean over $500$ episodes as in Figure~\ref{fig:env}. Every count of Section~\ref{sec:rate}
is then recomputed on the redrawn columns, with all nine methods and again with only the seven we did
not write. Table~\ref{tab:bootpanels} gives each count's point value and central $95\%$ interval.

\begin{table}[h]
\caption{Panel counts of Section~\ref{sec:rate} under $1000$ paired task resamples. Every row counts
panels out of $16$ except the changes of recommendation, which counts changes.}
\label{tab:bootpanels}
\begin{center}
\small
\setlength{\tabcolsep}{6pt}
\begin{tabular}{l|cc|cc}
\toprule
& \multicolumn{2}{c|}{\textbf{all nine methods}} & \multicolumn{2}{c}{\textbf{without our two}} \\
\textbf{count} & point & $95\%$ interval & point & $95\%$ interval \\
\midrule
four metrics disagree & $12$ & $[11,\,13]$ & $12$ & $[12,\,13]$ \\
recommendation changes in $[0.05,\,0.60]$ & $9$ & $[8,\,11]$ & $12$ & $[10,\,12]$ \\
ratio form changes in $[0.05,\,0.60]$ & $4$ & $[2,\,7]$ & $6$ & $[3,\,7]$ \\
additive minus ratio form & $5$ & $[2,\,7]$ & $6$ & $[4,\,9]$ \\
cheapest method recommended, additive & $7$ & $[5,\,8]$ & $7$ & $[6,\,8]$ \\
cheapest method recommended, ratio form & $3$ & $[2,\,4]$ & $3$ & $[3,\,4]$ \\
changes of recommendation in $[0.05,\,0.60]$ & $14$ & $[11,\,17]$ & $18$ & $[13,\,20]$ \\
recommendation changes in $[0,\,0.60]$ & $11$ & $[9,\,12]$ & $12$ & $[11,\,13]$ \\
three or more methods can be recommended & $12$ & $[10,\,13]$ & $12$ & $[10,\,13]$ \\
\bottomrule
\end{tabular}
\end{center}
\end{table}

\rev{Over the two declared windows, the difference between the two forms} holds on the resamples and not
only at the point. The additive form's recommendation changes on more panels than the ratio form's in
$99.9\%$ of resamples with all nine methods and in every resample with the seven, and the
cheapest method is recommended on more panels under it in every resample under both pools\rev{;
Appendix~\ref{app:calib} traces the difference to the ratio form's window}. Removing
our two methods raises each count of change, from $9$ to $12$ panels whose recommendation changes
inside the window and from $14$ to $18$ changes in all, so none of these counts rests on the pool
containing anything of ours. Proposition~\ref{prop:lamstar} needs no interval: it holds for any pair of columns, and
therefore on every resample.

\paragraph{The cells.} The same test runs one level down, on each of ToolMaze's $20$ cells per model,
a band crossed with one injection mode over $100$ tasks. A cell is counted when $\arg\max_k V_k$ at
the two ends of the interval names different methods in at least $95\%$ of the resamples. The test
is a lower bound on how often the recommendation changes, since a cell whose recommendation changes
inside the interval and changes back before the far end is not counted.

\begin{table}[h]
\caption{ToolMaze cells per model whose recommendation at the two ends of the interval differs in at
least $95\%$ of the resamples, out of $20$.}
\label{tab:bootcells}
\begin{center}
\small
\setlength{\tabcolsep}{7pt}
\begin{tabular}{l|cc}
\toprule
\textbf{cells with support} $\ge 0.95$ & \texttt{deepseek-v4-flash} & \texttt{kimi-k2.6} \\
\midrule
all nine methods & $8/20$ & $9/20$ \\
only the seven we did not write & $6/20$ & $10/20$ \\
all nine, $\rate\in[0,4]$ & $15/20$ & $17/20$ \\
only the seven, $\rate\in[0,4]$ & $15/20$ & $16/20$ \\
\bottomrule
\end{tabular}
\end{center}
\end{table}

In Table~\ref{tab:bootcells}, the second row is again the one to read. Removing our two methods moves the count in opposite
directions on the two models, so the cell-level result does not depend on the pool either. The last
two rows widen the interval to $[0,4]$, where the recommendation changes with support in most cells. That is the endpoint
behaviour Section~\ref{sec:rate} sets aside, since a wide enough interval always ends at the cheapest
method, and it is the published window that makes the first two rows informative.

\section{Reproducibility statement}
\label{app:reproducibility}

The two claims the paper turns on can be checked without running any further episode. The value of
$\abit$ is read from a published scoring rule, and Table~\ref{tab:census} names the rule and the
suite for each value. \rev{Table~\ref{tab:scorers} gives the file and function each value is read
from, in the public repository of each benchmark.} The reordering bound is a function of the accuracy and token columns a
comparison already prints, proved in Appendix~\ref{app:proofs} and computable from
Table~\ref{tab:grid} with a calculator.

For the measurements, Appendix~\ref{app:roster} records how each third-party method enters the
comparison and the settings every method shares.

\begin{revblock}
\begin{table}[h]
\color{revcolor}  %
\caption{Where each value of $\abit$ in Table~\ref{tab:census} is read: the scoring function in each
benchmark's public repository, with its file and the line where it is defined.}
\label{tab:scorers}
\begin{center}
\scriptsize
\setlength{\tabcolsep}{5pt}
\begin{tabular}{@{}lll@{}}
\toprule
\textbf{Scoring rule} & \textbf{File and line} & \textbf{Function} \\
\midrule
\multicolumn{3}{@{}l}{BFCL: \texttt{github.com/ShishirPatil/gorilla} at commit \texttt{6ea5797}, paths under} \\
\multicolumn{3}{@{}l}{\quad\texttt{berkeley-function-call-leaderboard/bfcl\_eval/eval\_checker/}} \\
AST checker        & \texttt{ast\_eval/ast\_checker.py:554}                 & \texttt{parallel\_function\_checker\_no\_order} \\
multi-turn checker & \texttt{multi\_turn\_eval/multi\_turn\_checker.py:162} & \texttt{state\_checker} \\
\addlinespace[2pt]
\multicolumn{3}{@{}l}{GeoAgentBench: \texttt{github.com/geox-lab/GABench} at commit \texttt{f89537e}} \\
tool selection     & \texttt{evaluation/step\_by\_step.py:510}              & \texttt{calculate\_tool\_selection\_metrics} \\
parameter accuracy & \texttt{evaluation/step\_by\_step.py:620}              & \texttt{calculate\_parameter\_accuracy} \\
\addlinespace[2pt]
\multicolumn{3}{@{}l}{$\tau^2$-bench: \texttt{github.com/sierra-research/tau2-bench} at commit \texttt{93ee97b}} \\
action check       & \texttt{src/tau2/evaluator/evaluator\_action.py:7}     & \texttt{\_check\_actions} \\
\addlinespace[2pt]
\multicolumn{3}{@{}l}{ToolFailBench: \texttt{github.com/SoHarshh/ToolFailBench} at commit \texttt{c8be7fb}} \\
outcome class      & \texttt{evaluation/metrics.py:47}                      & \texttt{compute\_ctur} \\
\bottomrule
\end{tabular}
\end{center}
\end{table}
\end{revblock}

\begin{revblock}
\section{Recovery on and off under identical faults on ToolMaze}
\label{app:onoff}

The stress test of Section~\ref{sec:bit} measures what a call-matching rule charges for recovery
calls. It cannot show that a repair rescues a task, because BFCL does not execute calls. ToolMaze
can: it runs every call against its tool runtime, injects faults into the returns, and its judge
decides each episode by the success condition the benchmark defines for the task's complexity band
and injection mode, checked on the calls that executed \citep{zhu2026toolmaze}.

KAIJU and $\pisig$ share one plan-execute implementation, including its planner and answer prompts.
KAIJU never repairs, while $\pisig$ adds repair, so the two form a recovery-off and a recovery-on
configuration of one agent. Both run on the same tasks and fault schedule with the same model and
temperature, and each ran once per model, so pairing episodes by task and injection mode isolates
the effect of repair. Table~\ref{tab:onoff} covers the full set, $2{,}000$ episodes per model.

\begin{table}[h]
\color{revcolor}  %
\caption{Recovery on and off under identical faults on ToolMaze. Repair off is KAIJU, repair on is
$\pisig$; both run on the same tasks and fault schedule, and episodes are paired by task and mode.
Rescued counts episodes that fail with repair off and pass with it on, broken the reverse; $p$ is a
two-sided exact McNemar test on these two counts. Each mode row covers the four complexity bands.}
\label{tab:onoff}
\begin{center}
\small
\setlength{\tabcolsep}{5pt}
\begin{tabular}{lcccccc}
\toprule
\textbf{injection mode} & \textbf{episodes} & \textbf{repair off} & \textbf{repair on} & \textbf{rescued} & \textbf{broken} & $\boldsymbol{p}$ \\
\midrule
\multicolumn{7}{@{}l}{\texttt{deepseek-v4-flash}} \\
P0, no fault & $400$ & $0.5025$ & $0.5700$ & $56$ & $29$ & $0.005$ \\
P1, explicit, transient & $400$ & $0.0075$ & $0.5950$ & $235$ & $0$ & $<10^{-70}$ \\
P2, explicit, persistent & $400$ & $0.0075$ & $0.2250$ & $88$ & $1$ & $<10^{-24}$ \\
P3, silent, transient & $400$ & $0.0100$ & $0.5800$ & $229$ & $1$ & $<10^{-66}$ \\
P4, silent, persistent & $400$ & $0.0100$ & $0.1450$ & $56$ & $2$ & $<10^{-13}$ \\
\addlinespace[1pt]
P1--P4 pooled & $1600$ & $0.0088$ & $0.3862$ & $608$ & $4$ & $<10^{-174}$ \\
\midrule
\multicolumn{7}{@{}l}{\texttt{kimi-k2.6}} \\
P0, no fault & $400$ & $0.4375$ & $0.5325$ & $77$ & $39$ & $<10^{-3}$ \\
P1, explicit, transient & $400$ & $0.0025$ & $0.5375$ & $214$ & $0$ & $<10^{-64}$ \\
P2, explicit, persistent & $400$ & $0.0075$ & $0.2325$ & $92$ & $2$ & $<10^{-24}$ \\
P3, silent, transient & $400$ & $0.0100$ & $0.5450$ & $214$ & $0$ & $<10^{-64}$ \\
P4, silent, persistent & $400$ & $0.0150$ & $0.1700$ & $64$ & $2$ & $<10^{-16}$ \\
\addlinespace[1pt]
P1--P4 pooled & $1600$ & $0.0088$ & $0.3713$ & $584$ & $4$ & $<10^{-167}$ \\
\bottomrule
\end{tabular}
\end{center}
\end{table}

Under the four fault modes, repair takes accuracy from $0.0088$ to $0.3862$ on
\texttt{deepseek-v4-flash} and to $0.3713$ on \texttt{kimi-k2.6}, rescuing $608$ and $584$ episodes
while breaking $4$ on each. Repair also raises accuracy without an injected fault, from $0.5025$ to
$0.5700$ and from $0.4375$ to $0.5325$, with more episodes broken there ($29$ and $39$). The share of
triggers that land on an episode which would score correct anyway is small on ToolMaze
(Appendix~\ref{app:roster}), so almost every repair here is spent on an episode that fails without it.
\end{revblock}

\begin{revblock}
\section{Matching the ratio and additive forms}
\label{app:calib}

This appendix derives the calibration of Section~\ref{sec:rate-ratio} and gives its numbers panel by
panel. The additive form is $V_k(\rate) = a_k - \rate\,t_k/10^4$ (Equation~\ref{eq:line2}) and the
ratio form is $E_k(r) = a_k/(1 + r\,t_k/C_{\max})$, with $C_{\max}$ the token cost of the panel's most
expensive method. Both break ties toward the cheaper method.

\paragraph{The implied price.} A level set $E_k(r) = E$ is the line $a = E\,(1 + r\,t/C_{\max})$ in the
$(t,a)$ plane, and every such line passes through $(-C_{\max}/r,\,0)$. The ratio form therefore
recommends the method whose line from that point is steepest, and the slope of that line at method
$k$, in accuracy per $10^4$ tokens, is
\begin{equation*}
  p_k(r) \;=\; \frac{10^4\,a_k\,r}{C_{\max} + r\,t_k},
\end{equation*}
the price of $10^4$ tokens the ratio form implies at $k$. It rises with $r$ and stays below
$10^4 a_k/t_k$ for every $r$.

\paragraph{Matching a price.} Let $k^\ast$ be the method the additive form recommends at price
$\rate$, so the line of slope $\rate$ through $(t_{k^\ast}, a_{k^\ast})$ supports the panel from above.
Solving $p_{k^\ast}(r) = \rate$ gives
\begin{equation*}
  r^\ast \;=\; \frac{\rate\,C_{\max}}{10^4\,a_{k^\ast} - \rate\,t_{k^\ast}},
\end{equation*}
and at $r^\ast$ the ratio form's line through $k^\ast$ is that supporting line, so both forms
recommend $k^\ast$. Such an $r^\ast$ exists exactly when $\rate < 10^4 a_{k^\ast}/t_{k^\ast}$; above
this cap no ratio parameter expresses the additive preference.

\paragraph{The numbers.} The additive form is evaluated at $2{,}201$ evenly spaced prices in
$[0.05,\,0.60]$, and the ratio form on the same grid inside its window and at $r = 0$ and $20{,}001$
log-spaced values of $r$ from $10^{-4}$ to $10^{6}$ outside it, all on the full task sets of
Table~\ref{tab:grid} and Table~\ref{tab:gridB}. Table~\ref{tab:calib} gives the result per panel.
Wherever $r^\ast$ exists, the ratio form at $r^\ast$ recommends the additive form's method, on every
panel, as the identity requires. The cap binds on four panels, and on ToolMaze~C4 under
\texttt{kimi-k2.6} one method the additive form recommends is recommended by the ratio form at no $r$.

\begin{table}[h]
\color{revcolor}  %
\caption{The ratio form against the additive form, panel by panel. $C_{\max}$ is the token cost of
the panel's most expensive method. The implied price is $p_k(r)$ at the method the ratio form
recommends, over its declared window $r\in[0.05,\,0.60]$. The next three columns count the distinct
methods each form recommends: the additive form over $\rate\in[0.05,\,0.60]$, the ratio form over its
window, and the ratio form at any $r\ge0$. The last column is the share of the additive window above
the cap $10^4a_k/t_k$; $^{\dagger}$ marks the panel where one method the additive form recommends is
recommended by the ratio form at no $r$.}
\label{tab:calib}
\begin{center}
\small
\setlength{\tabcolsep}{4.5pt}
\begin{tabular}{lcccccc}
\toprule
& & \textbf{implied price,} & \multicolumn{3}{c}{\textbf{methods recommended}} & \textbf{cap} \\
\cmidrule(lr){4-6}
\textbf{Panel} & $\boldsymbol{C_{\max}}$ & \textbf{ratio window} & \textbf{additive} & \textbf{ratio, window} & \textbf{ratio, any $\boldsymbol{r}$} & \textbf{binds} \\
\midrule
\multicolumn{7}{@{}l}{\texttt{deepseek-v4-flash}} \\
BFCL-HO & $6{,}158$ & $[0.076,\,0.840]$ & $1$ & $1$ & $1$ & \textemdash \\
Movie Rec. & $48{,}275$ & $[0.009,\,0.098]$ & $1$ & $1$ & $1$ & \textemdash \\
FinQA & $14{,}777$ & $[0.013,\,0.137]$ & $1$ & $2$ & $3$ & \textemdash \\
ParallelQA & $96{,}944$ & $[0.004,\,0.041]$ & $3$ & $1$ & $3$ & $19\%$ \\
ToolMaze~C1 & $20{,}805$ & $[0.012,\,0.126]$ & $2$ & $1$ & $3$ & \textemdash \\
ToolMaze~C2 & $28{,}360$ & $[0.012,\,0.119]$ & $1$ & $2$ & $3$ & \textemdash \\
ToolMaze~C3 & $36{,}815$ & $[0.006,\,0.058]$ & $2$ & $2$ & $3$ & \textemdash \\
ToolMaze~C4 & $92{,}034$ & $[0.002,\,0.018]$ & $2$ & $1$ & $3$ & $46\%$ \\
\midrule
\multicolumn{7}{@{}l}{\texttt{kimi-k2.6}} \\
BFCL-HO & $5{,}634$ & $[0.085,\,0.926]$ & $1$ & $1$ & $1$ & \textemdash \\
Movie Rec. & $76{,}832$ & $[0.006,\,0.063]$ & $1$ & $1$ & $1$ & \textemdash \\
FinQA & $14{,}217$ & $[0.014,\,0.147]$ & $2$ & $1$ & $3$ & \textemdash \\
ParallelQA & $114{,}922$ & $[0.003,\,0.034]$ & $4$ & $1$ & $4$ & $27\%$ \\
ToolMaze~C1 & $8{,}245$ & $[0.027,\,0.220]$ & $3$ & $1$ & $3$ & \textemdash \\
ToolMaze~C2 & $11{,}441$ & $[0.031,\,0.283]$ & $1$ & $1$ & $2$ & \textemdash \\
ToolMaze~C3 & $14{,}986$ & $[0.014,\,0.123]$ & $2$ & $1$ & $2$ & \textemdash \\
ToolMaze~C4 & $35{,}256$ & $[0.004,\,0.032]$ & $3$ & $2$ & $3$ & $66\%$$^{\dagger}$ \\
\bottomrule
\end{tabular}
\end{center}
\end{table}

\end{revblock}

\end{document}